\documentclass[10pt,twocolumn,letterpaper]{article}

\usepackage[pagenumbers]{cvpr} 
\usepackage{array}
\usepackage[most]{tcolorbox}

\newtcblisting{jsonbox}[1]{
    enhanced,
    breakable,
    listing only,
    title={#1},
    colback=blue!2!white,
    colframe=blue!55!black,
    colbacktitle=blue!55!black,
    coltitle=white,
    fonttitle=\bfseries,
    boxrule=0.6pt,
    arc=2pt,
    left=6pt,
    right=6pt,
    top=5pt,
    bottom=5pt,
    before skip=8pt,
    after skip=8pt,
    listing options={
        basicstyle=\footnotesize\ttfamily,
        numbers=none,
        xleftmargin=0pt,
        breaklines=true,
        columns=fullflexible,
        keepspaces=true,
        showstringspaces=false,
        aboveskip=0pt,
        belowskip=0pt
    }
}

\usepackage{multirow}
\usepackage{pifont}

\makeatletter
\renewcommand\@makefntext[1]{%
  \noindent\@makefnmark\,#1%
}
\makeatother

\definecolor{cvprblue}{rgb}{0.21,0.49,0.74}
\usepackage[pagebackref,breaklinks,colorlinks,allcolors=cvprblue]{hyperref}

\def\confName{CVPR}
\def\confYear{2027}

\renewcommand{\maketitlesupplementary}{%
  \begin{center}
    {\Large\textbf{\thetitle}\\[0.5em]
    Supplementary Material\\[1.0em]}
  \end{center}
}

\title{VideoLedger: Index-and-Revisit Memory for Long-Horizon \\Video Stream Understanding}

\author{Yikun Liu$^{1,2*}$, Haicheng Wang$^{3}$, Fan Zhang$^{3}$, Zequn Yang$^{1}$, Yuan Liu$^{3}$, Zhongyin Zhao$^{3}$,\\[2pt]
Le Tian$^{3}$, Xiao Zhou$^{3}$, Jiangchao Yao$^{2}$, Yanfeng Wang$^{1\dagger}$, Weidi Xie$^{1\dagger}$ \\[3pt]
$^{1}$School of Artificial Intelligence, Shanghai Jiao Tong University, China \\
$^{2}$CMIC, Shanghai Jiao Tong University, China \\
$^{3}$WeChat AI, Tencent Inc., China
}

\begin{document}
\maketitle

\renewcommand{\thefootnote}{\fnsymbol{footnote}} 
\footnotetext[1]{Work was done during internship in WeChat.}
\footnotetext[2]{Corresponding authors.}

\begin{abstract}
    Large multimodal models (LMMs) remain limited when reasoning over continuously growing visual histories spanning hours, weeks, or months.
    Reprocessing the accumulated video for every new question becomes increasingly impractical, while relying on compact memory alone risks losing details that may become decisive for future questions.
    We introduce \textbf{VideoLedger}, a training-free framework that follows an \emph{index-and-revisit} paradigm for long-horizon streaming video understanding.
    As each clip arrives, VideoLedger appends timestamped visual narratives and audio transcripts to chronological Markdown timelines, forming a question-agnostic index linked to the source video.
    At question time, an off-the-shelf LMM navigates the index using only standard file operations---lookup and scoped reading---and selectively revisits timestamp-linked source clips when the textual records are insufficient.
    This design separates efficient long-range evidence navigation from fine-grained visual verification.
    Stored as persistent text outside the active reasoning context, the index is naturally harness-friendly and remains accessible after context compaction, without a learned retriever or graph traversal.
    Notably, this simple navigation interface proves highly effective: across ten hour-, week-, and month-scale benchmarks, VideoLedger achieves the best results among compared methods in ultra-long, robot-centric, and general long-video settings, with consistent gains across Qwen, GPT, and Gemini backbones.
    Further analyses show complementary benefits from textual and revisited visual evidence, accurate temporal grounding, and a favorable accuracy--latency trade-off.
    The project page is publicly available \href{https://code-kunkun.github.io/VideoLedger/}{\textcolor{blue!70!black}{here}}.
\end{abstract}    
\section{Introduction}

Multimodal systems are moving from understanding isolated videos to reasoning
over continuously accumulated visual experience. A wearable assistant,
household robot, or embodied agent may observe an open-ended video stream and
later be asked about events that occurred days, weeks, or months earlier. In
this setting, video arrives incrementally, has no predefined endpoint, and
must be retained before future questions are known. As the observed history
grows, repeatedly processing the accumulated video for every new question
becomes increasingly impractical.

\begin{figure*}[t]
    \centering
    \includegraphics[width=0.98\textwidth]{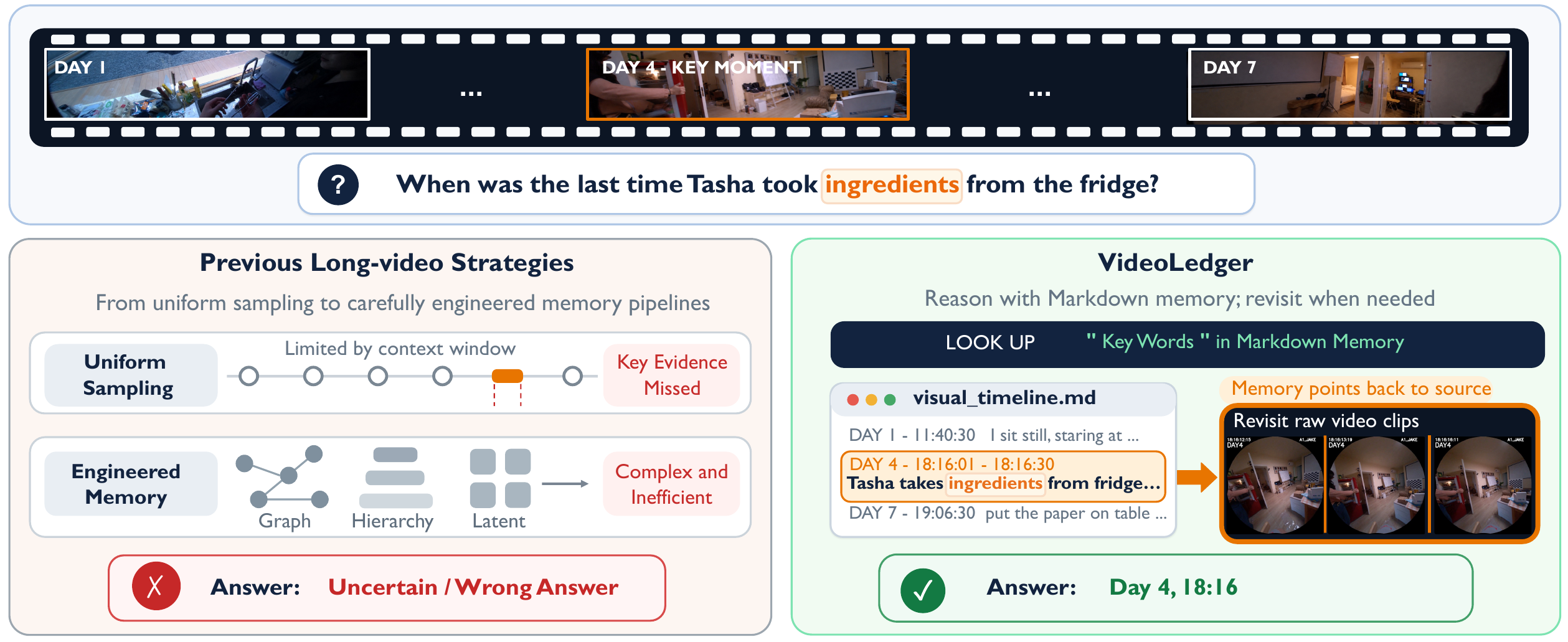}
    \vspace{-5pt}
    \caption{\textbf{The motivation of VideoLedger.}
Prior strategies either rely on sparse uniform samples, which may miss key evidence, or compress videos into carefully engineered memory structures.
VideoLedger instead stores a readable, timestamped Markdown memory that supports direct reasoning and, when needed, guides selective revisiting of the original video.}
    \label{fig:teaser}
    \vspace{-15pt}
\end{figure*}

Most long-video methods, however, are designed primarily for a
\emph{closed-video} setting, in which a completed video is available before
question answering. Existing approaches typically rely on three strategies:
\textbf{(i) sparse frame sampling} selects a limited set of frames.
Uniform sampling may miss brief yet decisive events.
Adaptive keyframe sampling balances question relevance and temporal coverage~\citep{tang2025adaptive, ye2025re, luo2026video}, but selects frames before downstream reasoning and
cannot retrieve new evidence as multi-hop reasoning unfolds;
\textbf{(ii) visual compression} merges, prunes, or aggregates visual tokens to shorten the input~\citep{shi2026attend,wang2026earlytom,wang2026points,shen2026fastvid,ye2025voco}, at the risk of losing fine-grained visual details;
\textbf{(iii) external memory and agentic retrieval} organize observations into
clip databases, hierarchies, knowledge graphs, or learned
memories~\citep{zhang2026deep,yeo2026worldmm,yin2026videoarm,li2026bridging}.
These systems enable question-dependent evidence access, often through embedding-based retrievers, global memory organization or graph traversal.
In agentic approaches, this access becomes part of an iterative process of locating, inspecting, and combining evidence.

Coordinating such multi-round tool use and context growth is increasingly handled by general-purpose agent harnesses such as Codex and Claude Code~\citep{openai_codex,anthropic2025claudecode}, making \emph{harness compatibility} a practical objective for streaming video agents.
Two harness constraints are central: \textbf{(i) image-based video access}, where passing extracted frames to tools like \texttt{view\_image} rapidly consumes active context; and \textbf{(ii) context compaction}, where long sessions condense older history and discard earlier frames~\citep{anthropic2025claudecode,openai2026compaction}.
Both favor keeping memory outside the active context as searchable text, loading raw frames only when necessary.



To this end, we introduce \textbf{VideoLedger}, a training-free \textbf{index-and-revisit} framework for long-horizon streaming video understanding that separates \textit{evidence navigation} from \textit{evidence verification}. As each clip arrives, VideoLedger independently generates visual narrations and audio transcripts and appends them to chronological, question-agnostic Markdown timelines, leaving earlier records intact while timestamps retain links to the source clips. At question time, an off-the-shelf LMM navigates these timelines via ordinary file search and reading, inspecting matched records and their temporal neighborhoods to guide further searches. It answers directly when the text is sufficient; otherwise, it revisits the linked source clips to resolve missing or ambiguous visual details. Because this \textit{harness-friendly} index persists outside the conversation context, the agent can reread records or return to the source after compaction, reusing the same memory across questions and reasoning backbones without a learned retriever, embedding index, or graph traversal.

We evaluate VideoLedger on \textbf{ten long-video QA benchmarks} spanning hour-, week-, and month-scale histories. VideoLedger achieves the best results among compared methods across ultra-long, robot-centric, and general hour-level settings, with the same textual memories and access interface supporting Qwen, GPT, and Gemini backbones. Ablations establish the complementary roles of textual evidence and selective source revisit. Grounding and efficiency analyses further show improved temporal localization and a better accuracy--latency trade-off.


Our contributions are threefold: 
(i) We propose a question-agnostic video memory that incrementally stores timestamped visual narratives and audio transcripts as Markdown, preserving direct links to source clips independently of the active conversation context;
(ii) We introduce \textbf{VideoLedger}, a training-free, harness-friendly index-and-revisit
    framework built on this memory. Notably, we find that ordinary file search
    and scoped reading enable effective evidence navigation,
    without learned retrievers or graph traversal, while selective source
    revisiting provides visual verification when the text is insufficient;
(iii) Across ten hour- to month-scale benchmarks and three LMM families,
    VideoLedger achieves state-of-the-art performance in ultra-long,
    robot-centric, and general hour-level settings, together with improved temporal localization and a favorable accuracy--latency trade-off.

\section{Related Work}

\noindent \textbf{Long video understanding.}
Large multimodal models~(LMMs) have shown strong question answering and dialogue abilities on short clips~\citep{li2025videochat,zhang2023video,maaz2024video}, but long videos remain challenging because relevant evidence may be sparse and temporally distant.
Benchmarks such as EgoSchema, Video-MME, MLVU, LVBench, and LongVideoBench~\citep{mangalam2023egoschema,fu2025video,zhou2025mlvu,wang2025lvbench,wu2024longvideobench} evaluate minute- to hour-scale understanding, while EgoLifeQA, Ego-R1, EgoMemReason, and MM-LifeLong~\citep{yang2025egolife,tian2025ego,wang2026egomemreason,chen2026towards} extend evaluation to week- and month-scale visual histories.
Existing approaches~\citep{li2024llama,weng2024longvlm,shen2024longvu,zhang2024long,shu2025video,wang2026points} mainly improve scalability by compressing visual tokens, merging segment-level features, removing redundant spatio-temporal tokens, or extending context length.
While effective, these methods can still discard sparse evidence that is crucial for later reasoning.

\vspace{2pt}
\noindent \textbf{Streaming video understanding.}
Streaming video understanding processes continuous observations online and answers questions arriving at arbitrary times, requiring models to retain past evidence under bounded computation~\citep{zhang2025flash,huang2025online,di2025rekv,li2025lion,ning2025livevlm,guan2026video,qian2025dispider}.
Benchmarks such as OVBench and OVO-Bench evaluate temporal awareness under questions concerning past, current, and future events~\citep{huang2025online,niu2025ovo}.
Existing methods typically maintain compact latent visual states: Flash-VStream and VideoChat-Online use structured memory banks, while ReKV and LiveVLM store and retrieve visual KV caches.
Although effective for online inference, these representations rely on model-specific latent memories or cache mechanisms.
In contrast, VideoLedger maintains a source-linked textual index that an off-the-shelf LMM can directly look up and read, while retaining timestamped access to source clips for selective revisiting.

\vspace{2pt}

\noindent \textbf{Long video memory.}
Early systems~\citep{song2024moviechat,he2024ma} compress streams into sparse or recurrent states, whereas recent approaches couple structured memories with agentic search: VideoAgent~\citep{fan2024videoagent}, WorldMM~\citep{yeo2026worldmm}, and AdaVideoRAG~\citep{xue2025adavideorag} retrieve over tracked-object, multi-scale, or graph-structured memories; Deep Video Discovery~\citep{zhang2026deep} and VideoSeek~\citep{lin2026videoseek} cast long-video QA as tool-guided search over multi-granular observations; and DrVideo~\citep{ma2025drvideo} and VideoARM~\citep{yin2026videoarm} dynamically enrich or update document and hierarchical memories during reasoning.
While also acquiring evidence iteratively, VideoLedger differs in three ways: \textbf{(i)} its index is strictly append-only and clip-independent rather than relying on global graphs or hierarchical reorganization, suiting open-ended streams; \textbf{(ii)} it replaces embedding retrievers, object databases, and bespoke tool APIs with plain-text lookup and scoped reading natively supported by agent harnesses; and \textbf{(iii)} its timeline remains read-only across queries, recovering fine-grained visual details via timestamp-linked source revisits rather than query-time memory updates.
\section{Method}
\label{sec:method}

\begin{figure*}[t]
    \centering
    \includegraphics[width=0.98\textwidth]{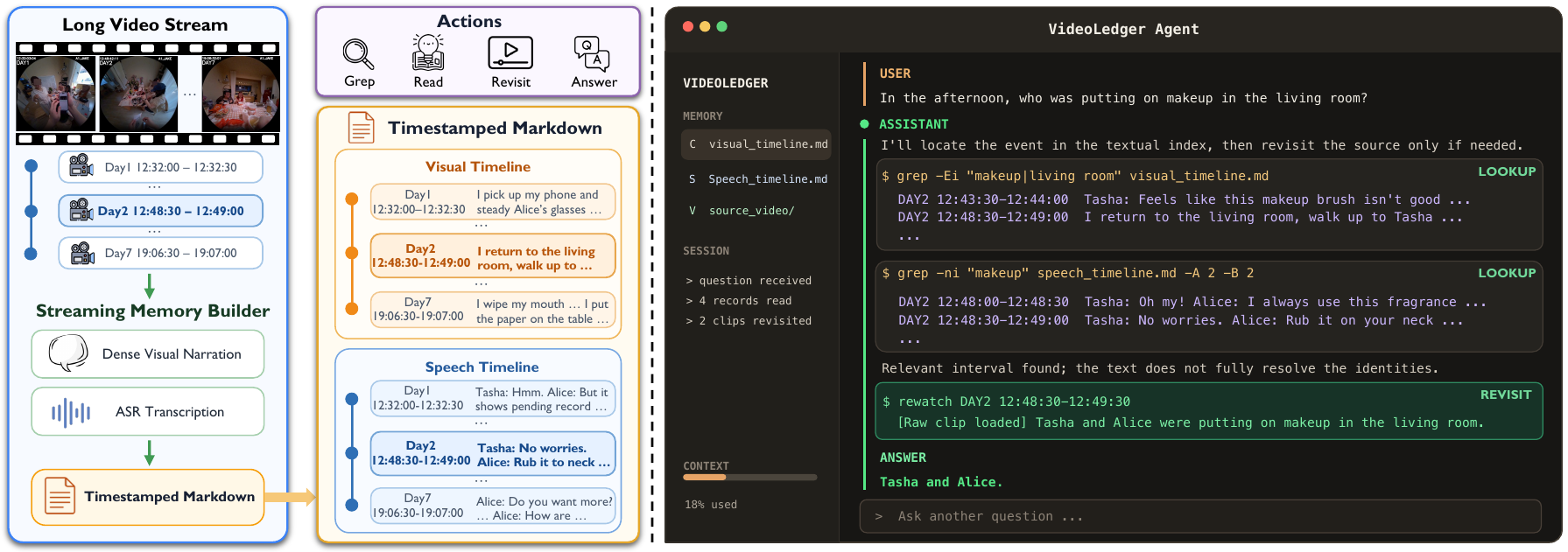}
    \vspace{-2pt}
    \caption{\textbf{Overview of VideoLedger.}
\textbf{Left:} As clips arrive, the streaming memory builder converts them
into visual narrations and speech records and appends them to timestamped Markdown
timelines.
\textbf{Right:} At question time, an LMM adaptively looks up and reads these
timelines, selectively revisits source clips when textual evidence is
insufficient, and then answers the question.}
    \label{fig:method}
    \vspace{-10pt}
\end{figure*}

VideoLedger follows the \emph{index-and-revisit} paradigm illustrated in
Fig.~\ref{fig:method}. As video arrives, it incrementally constructs a
source-linked textual index from visual clips and audio transcripts. 
When a question is posed, an off-the-shelf LMM adaptively navigates this index and
revisits selected source intervals only when the textual records are insufficient. 
The framework is training-free and separates compact 
long-range evidence navigation from fine-grained source verification.

\subsection{Problem Formulation}

We consider a system that continuously observes an open-ended audiovisual
stream. At any step $K$, the observed history is the finite prefix
\begin{equation*}
    \mathcal{S}_K
    =
    \bigl((\tau_1,c_1),(\tau_2,c_2),\ldots,(\tau_K,c_K)\bigr),
\end{equation*}
where $c_k$ denotes the $k$-th arriving audiovisual clip and
$\tau_k=[b_k,e_k]$ denotes its temporal span in the stream. A question $q$
may arrive after any observed prefix $\mathcal{S}_K$, and the goal is to
predict an answer $\hat{y}$ from the accumulated history.

Unlike conventional long-video QA, the stream has no predefined endpoint,
and downstream questions are unknown when its clips are first observed.
A suitable system must therefore support two operations: \emph{incremental indexing}, 
which incorporates each arriving clip without reprocessing earlier source clips, 
keeping per-clip update cost independent of history length so indexing can keep pace with the stream,
and \emph{question-adaptive access}, which selects only a small portion of the accumulated history for answering.
VideoLedger realizes these operations through an append-only, source-linked
textual index and selective access to the retained source clips.

\subsection{Streaming Multimodal Memory Construction}

\textbf{Incremental clip-wise indexing.}
The incoming stream is processed as a sequence of temporal clips. At step
$k$, VideoLedger receives the newly arrived clip $c_k$ with temporal span
$\tau_k=[b_k,e_k]$. We use non-overlapping 30-second clips by default, such
that $e_k-b_k=\Delta$ with $\Delta=30$ seconds. For each modality
$z\in\{\mathrm{vis},\mathrm{sp}\}$, VideoLedger generates a textual record
$h_k^z$ from the current clip and appends it to the corresponding timeline:
\begin{equation*}
    \mathcal{M}_k^z
    =
    \mathcal{M}_{k-1}^z
    \mathbin{\Vert}
    \bigl[(\tau_k,h_k^z)\bigr].
\end{equation*}
Here $\Vert$ denotes ordered concatenation.
This update depends only on the newly arrived clip $c_k$; previously
constructed records are neither recomputed nor reorganized.
Such clip-independent, append-only construction keeps indexing noise local to individual entries, structurally avoiding the cross-step error compounding of recurrent or iteratively merged memories while indexing an open-ended stream without knowledge of future questions.

\vspace{2pt}
\noindent \textbf{Complementary textual records.} Each clip contributes two modality-specific records.
The visual narration timeline contains timestamped textual descriptions of observed visual content; the speech timeline contains transcripts when speech is available. 
The visual narrative record $h_k^{\mathrm{vis}}$ is generated by a vision-language
model and describes visible events, people, objects, attributes, scene
context, spatial relations, and readable on-screen text. The speech record
$h_k^{\mathrm{sp}}$ is generated by automatic speech recognition and
preserves speech and dialogue that may not be recoverable from
the visual observations alone. The two timelines retain complementary information and
can be accessed independently at question time.

The records are serialized as chronological \texttt{Markdown} timelines.
Each entry follows the form
\begin{center}
    \texttt{HH:MM:SS--HH:MM:SS --- textual record}.
\end{center}
This plain-text representation allows an off-the-shelf LMM to directly look up relevant records and read selected line ranges, without a learned retriever, embedding index, or graph-specific traversal.
Each record is prefixed with the temporal span of its corresponding source clip.
When a located record lacks the visual detail needed to answer the question, the system uses this interval to load the corresponding raw clip for selective revisiting.
The textual timeline therefore serves both as a readable index for evidence navigation and as a direct route back to the original visual evidence.

\subsection{Adaptive Index-and-Revisit Reasoning}

Given a question $q$, the LMM iteratively navigates the visual and speech timelines to acquire evidence. 
It answers directly when the textual evidence is sufficient; otherwise, it revisits the corresponding source intervals for visual verification.

Let $\mathcal{E}^{(r-1)}$ denote the interaction history available at the beginning of round $r$,
comprising all previous actions and their returned observations. 
Based on the question~($q$) and history~($\mathcal{E}^{(r-1)}$), the LMM selects one of four actions:

\begin{equation*}
    a^{(r)}
    \in
    \{
    \textsc{Lookup},
    \textsc{Read},
    \textsc{Revisit},
    \textsc{Answer}
    \},
\end{equation*}


\noindent \textbf{Question-adaptive lookup.}
The \textsc{Lookup} action allows the LMM to compose keyword or regular-expression queries from the question, answer choices when available, and evidence accumulated in earlier rounds. 
We instantiate this action with executable \texttt{grep} operations. 
For the action
$a^{(r)}=\textsc{Lookup}(z^{(r)},u^{(r)})$, where
$z^{(r)}\in\{\mathrm{vis},\mathrm{sp}\}$ selects the visual or speech timeline and $u^{(r)}$ denotes the executable lookup query.
The query $u^{(r)}$ may contain one or multiple keywords or regular-expression patterns; their number is not predefined but is determined dynamically by the LMM in each round based on the question and the evidence accumulated so far.
The interface then returns matching records from the selected timeline:
\begin{equation*}
    \mathcal{G}^{(r)}
    =
    \left\{
        (\tau_k,h_k^{z^{(r)}})\in\mathcal{M}_K^{z^{(r)}}
        \;\middle|\;
        u^{(r)}\text{ matches }h_k^{z^{(r)}}
    \right\}.
\end{equation*}
Each returned record retains its timestamp, allowing the LMM to inspect neighboring records or revisit the linked source interval. 
Because lookup is iterative, the LMM can reformulate unsuccessful queries, combine multiple keywords, switch between visual and speech timelines, and impose temporal constraints based on previous observations.

\vspace{2pt}
\noindent \textbf{Scoped reading.}
Lookup identifies candidate records but may omit their surrounding event context.
To inspect a selected region, the LMM invokes
$\textsc{Read}(z^{(r)},L^{(r)})$, where $L^{(r)}$ specifies one or more line ranges in the selected timeline. The system returns the corresponding scoped context:
\begin{equation*}
    \mathcal{C}^{(r)}
    =
    \mathsf{read}
    \bigl(\mathcal{M}_K^{z^{(r)}},L^{(r)}\bigr).
\end{equation*}
The scope $L^{(r)}$ may specify individual matched entries, a local temporal window, or a broader line range. 
Scoped reading restores nearby context without inserting the complete accumulated timeline into the LMM context.

\vspace{2pt}
\noindent \textbf{Timestamp-guided source revisit.}
Textualization inevitably omits or ambiguously describes some fine-grained visual details.
When the retrieved visual and speech records are insufficient, the LMM selects a set of candidate source intervals $\mathcal{B}^{(r)}\subseteq\{\tau_1,\ldots,\tau_K\}$ and invokes $\textsc{Revisit}(\mathcal{B}^{(r)})$.
The system returns the corresponding raw clips:
\begin{equation*}
    \mathcal{V}^{(r)}
    =
    \left\{
        c_k
        \;\middle|\;
        \tau_k\in\mathcal{B}^{(r)}
    \right\}.
\end{equation*}
The revisited clips allow the LMM to verify visual details such as object and person identities, attributes, spatial relations, short actions, and visible text.
By grounding source access in selected timestamps, VideoLedger limits raw-video processing to a small set of question-relevant intervals.

\vspace{2pt}
\noindent \textbf{Iterative evidence accumulation.}
Each non-terminal action returns an observation $o^{(r)}$, which may contain matched textual records, scoped context, or revisited raw clips.
The selected action and its observation are appended to the interaction history:
\begin{equation*}
    \mathcal{E}^{(r)}
    =
    \mathcal{E}^{(r-1)}
    \mathbin{\Vert}
    \bigl(a^{(r)},o^{(r)}\bigr),
\end{equation*}
where $\Vert$ denotes ordered concatenation.
The LMM conditions each subsequent action on the accumulated interaction history, allowing it to refine its lookup, expand the reading scope, or request visual verification as needed.
The process terminates when the LMM emits $\textsc{Answer}(\hat{y})$ or reaches the maximum interaction-round budget.

\subsection{Scalability and Extensibility}

VideoLedger scales through append-only construction and selective question-time access: processing a new segment depends only on that segment without reprocessing earlier video. 
The default 30-second segmentation is not fundamental; the same
framework supports variable-length intervals based on scene changes or
event boundaries. The textual index is also extensible: additional
timestamped records---such as entity, location, sensor, or shot- and motion-level cues for tasks like video editing (Sec.~\ref{subsec:ablation})---can be appended under the same lookup, reading, and source-access interface.



\section{Experiments}
\label{sec:exp}

\subsection{Experimental Setup}

\noindent \textbf{Evaluation benchmarks and metrics.}  
We evaluate VideoLedger on ten long-video question-answering benchmarks covering diverse temporal scales and application settings.
EgoLifeQA~\citep{yang2025egolife}, Ego-R1~\citep{tian2025ego}, and EgoMemReason~\citep{wang2026egomemreason} evaluate week-level egocentric video understanding, while MM-Lifelong~\citep{chen2026towards} targets lifelong multimodal understanding over a month-level horizon.
M3-Bench-Robot~\citep{long2025seeing} evaluates long-video reasoning in robot-centric scenarios.
We further include five general hour-level benchmarks: VideoMME-Long~\citep{fu2025video}, LongVideoBench-Long~\citep{wu2024longvideobench}, ScaleLong~\citep{ma2025scalelong}, VideoOdyssey~\citep{he2026videoodyssey}, and LVBench~\citep{wang2025lvbench}.
For video QA, we report accuracy, using exact option matching for multiple-choice questions and LMM-based judging for open-ended answers.


\begin{table*}[t]
    \centering
    \caption{Comparison with state-of-the-art methods across long-video QA benchmarks. EgoMem, MM-Life, M3-R, VMME-L, LVB-L, ScaleL, VO-V, and VO-AV abbreviate EgoMemReason, MM-Lifelong-Month, M3-Bench-Robot, VideoMME-Long, LongVideoBench-Long, ScaleLong, VideoOdyssey-V, and VideoOdyssey-AV, respectively. Models in parentheses denote the reasoning backbones.}
    \vspace{-2pt}
    \label{tab:sota}
    \small
    \setlength{\tabcolsep}{1.2pt}
    \renewcommand{\arraystretch}{1.05}
    \begin{tabular*}{\linewidth}{@{\extracolsep{\fill}}l*{11}{c}@{}}
    \toprule
    \multirow{2}{*}{\textbf{Model}} &
    \multicolumn{5}{c}{\textbf{Ultra-long / Robot}} &
    \multicolumn{6}{c}{\textbf{Hour-level}} \\
    \cmidrule(lr){2-6}\cmidrule(lr){7-12}
    & \textbf{EgoLife} & \textbf{Ego-R1} & \textbf{EgoMem} &
    \textbf{MM-Life} & \textbf{M3-R} & \textbf{VMME-L} &
    \textbf{LVB-L} & \textbf{ScaleL} & \textbf{VO-V} &
    \textbf{VO-AV} & \textbf{LVBench} \\
    \textit{Avg. duration} & \textit{7d} & \textit{7d} & \textit{7d} &
    \textit{14d} & \textit{0.57h} & \textit{0.69h} & \textit{0.40h} &
    \textit{1.43h} & \textit{1.82h} & \textit{1.82h} & \textit{1.12h} \\
    \midrule
    \multicolumn{12}{l}{\textit{\textbf{Base Model}}} \\
    Qwen3.6-27B~\citep{qwen36_27b} &
    34.8 & 42.0 & 34.2 & 9.8 & 26.4 & 63.6 & 65.4 & 55.5 & 42.1 & 36.9 & 49.1 \\
    GPT-5~\citep{singh2025openai} &
    39.6 & 45.8 & 27.8 & 15.7 & 28.6 & 72.8 & 63.2 & 60.3 & 49.7 & 43.0 & 55.5 \\
    Gemini-3.1-Pro~\citep{google2026gemini31pro} &
    46.6 & 60.3 & 45.2 & 14.1 & 31.6 & 82.4 & 77.1 & 73.7 & 72.7 & 53.8 & 79.2 \\
    Gemini-3.5-Flash~\citep{google2026gemini35flash} &
    43.4 & 51.0 & 46.8 & 13.9 & 33.2 & 82.3 & 77.8 & 72.4 & 71.9 & 53.3 & 78.6 \\
    \midrule
    \multicolumn{12}{l}{\textit{\textbf{Memory-based Video LLMs}}} \\
    EgoRAG~\citep{yang2025egolife} &
    36.0 & - & - & - & - & - & - & - & - & - & - \\
    Ego-R1~\citep{tian2025ego} &
    36.0 & 46.0 & 25.8 & - & - & - & - & - & - & - & - \\
    M3-Agent~\citep{long2025seeing} &
    53.5 & 52.0 & - & - & 30.7 & - & - & - & - & - & - \\
    WorldMM~\citep{yeo2026worldmm} &
    65.6 & 65.3 & 30.6 & - & - & 76.6 & - & - & - & - & 61.9 \\
    ReMA~\citep{chen2026towards} &
    - & - & - & 18.6 & - & - & - & - & - & - & - \\
    MAGIC-Video~\citep{li2026bridging} &
    67.6 & 64.7 & - & 24.5 & - & - & - & - & - & - & - \\
    DVD~\citep{zhang2026deep} &
    - & - & - & - & - & 67.3 & 68.6 & - & - & - & 76.0 \\
    AVP~\citep{wang2026active} &
    - & - & - & - & - & 81.9 & 70.0 & - & - & - & 74.8 \\
    VideoARM~\citep{yin2026videoarm} &
    - & - & - & - & - & 81.2 & 76.4 & - & - & - & 79.7 \\
    VideoSeek~\citep{lin2026videoseek} &
    - & - & - & - & - & 81.2 & 73.5 & - & - & - & 76.7 \\
    MERIT~\cite{choi2026keep} &
    71.2 & - & - & - & - & 77.7 & - & - & - & - & 71.8 \\
    \midrule
    \multicolumn{12}{l}{\textit{\textbf{Ours}}} \\
    VideoLedger (Qwen3.6-27B) &
    70.4 & 75.3 & 39.6 & 31.0 & 61.9 & 81.6 & 74.8 & 68.6 & 64.8 & 61.3 & 76.2 \\
    VideoLedger (GPT-5) &
    72.8 & 76.3 & 41.4 & 33.2 & \textbf{63.6} & 83.3 & 78.0 & 69.7 & 76.0 & 67.5 & 79.5 \\
    VideoLedger (Gemini-3.1-Pro) &
    \textbf{79.6} & \textbf{81.7} & \textbf{49.0} & \textbf{43.3} & 63.1 &
    \textbf{87.7} & \textbf{81.9} & \textbf{75.2} & \textbf{82.3} & \textbf{76.1} & \textbf{83.4} \\
    \bottomrule
    \end{tabular*}
\end{table*}
\vspace{2pt}
\noindent \textbf{Implementation details.}
We segment videos into 30-second clips by default.
To ensure fair comparison on ultra-long benchmarks with released clip-level visual narratives, we reuse the records from WorldMM~\citep{yeo2026worldmm} (EgoLifeQA, Ego-R1, EgoMemReason) and MAGIC-Video~\citep{li2026bridging} (MM-Lifelong).
Where such records are unavailable, we generate dense clip narratives with Gemini-3.1-Pro~\citep{google2026gemini31pro}, and additionally ablate Qwen3.6-27B~\citep{qwen36_27b} as the captioner.
To build the speech timeline, we use released SRT transcripts when provided and otherwise transcribe audio with Qwen3-ASR-1.7B~\citep{shi2026qwen3}.
All constructed memories remain fixed and shared across reasoning backbones.
When a query timestamp is provided, both timeline and source-clip access are causally restricted to the prefix observed up to that time, preventing future leakage.
We instantiate VideoLedger with Qwen3.6-27B, GPT-5~\citep{singh2025openai}, and Gemini-3.1-Pro for index lookup, scoped reading, source revisiting, and answering, with a budget of 10 rounds per question; unless stated otherwise, ablations and analyses use Gemini-3.1-Pro as the reasoning backbone.
By default, source revisiting samples each 30-second clip at 1\,fps (up to 30 frames) and loads at most 10 clips per question ($\le$300 frames in total), whereas direct-inference baselines uniformly sample 1,024 frames per video (50 frames for GPT-5 due to its input limit).
Further details are provided in the supplementary materials.

\subsection{Comparison with State-of-the-Art Methods}

Table~\ref{tab:sota} compares VideoLedger with direct inference using the same base models and with existing memory-based video LLMs.
The first five benchmark columns cover week- and month-level videos as well as the robot-centric M3-Bench, while the remaining columns evaluate general hour-level video understanding.
We make three observations.
\textbf{(i) Strong performance on ultra-long videos.}
VideoLedger achieves the best results across all four ultra-long benchmarks, covering week-long egocentric videos and month-level multimodal histories.
It consistently surpasses both direct inference and prior memory-based approaches, demonstrating its ability to preserve and recover sparse evidence over exceptionally long temporal horizons.
\textbf{(ii) Generalization across temporal scales and settings.}
Beyond ultra-long videos, VideoLedger achieves the best result on the robot-centric M3-Bench and across all five hour-level benchmarks.
This broad coverage shows that the index-and-revisit paradigm is effective across different video durations, domains, and modalities.
\textbf{(iii) Compatibility with and scaling across diverse LMM backbones.}
Holding the constructed index fixed across rows to isolate reasoning capability (with captioner choice ablated in Table~\ref{tab:ablation_caption_model}), VideoLedger delivers strong gains across Qwen, GPT, and Gemini without model-specific adaptation.
Performance scales consistently with stronger reasoning backbones, with Gemini-3.1-Pro achieving the best overall results, demonstrating a plug-and-play framework that continues to benefit from advances in general-purpose LMMs.

\subsection{Ablations and Analysis}
\label{subsec:ablation}



\textbf{Impact of visual narration quality.}
Table~\ref{tab:ablation_caption_model} decouples the visual captioner from the reasoning backbone using Qwen3.6-27B and Gemini-3.1-Pro.
We make two observations.
\textbf{(i) The gains are robust to the choice of visual captioner.}
Even when Qwen3.6-27B constructs its own visual timeline, VideoLedger reaches
\begin{table}[t]
    \centering
    \caption{Ablation of the caption model used for memory construction under different base LMMs.}
    \vspace{-5pt}
    \label{tab:ablation_caption_model}
    \small
    \renewcommand{\arraystretch}{1.05}
    \begin{tabular*}{\linewidth}{@{\extracolsep{\fill}}lccc@{}}
    \toprule
    \textbf{Visual Captioner} & \textbf{LVBench} & \textbf{VO-AV} & \textbf{VideoMME-L} \\
    \midrule
    \multicolumn{4}{@{}l}{\textit{\textbf{Reasoning Model: Qwen3.6-27B}}} \\
    Qwen3.6-27B & 73.0 & 55.7 & 80.6 \\
    Gemini-3.1-Pro & 76.2 & 61.3 & 81.6 \\
    \midrule
    \multicolumn{4}{@{}l}{\textit{\textbf{Reasoning Model: Gemini-3.1-Pro}}} \\
    Qwen3.6-27B & 82.7 & 74.7 & 87.3 \\
    Gemini-3.1-Pro & 83.4 & 76.1 & 87.7 \\
    \bottomrule
    \end{tabular*}
\end{table}
73.0, 55.7, and 80.6, improving over direct Qwen3.6-27B inference in Table~\ref{tab:sota} by 17.0--23.9 points.
Likewise, Gemini-3.1-Pro paired with Qwen3.6-27B narrations stays within 0.4--1.4 points of the accuracy obtained with Gemini narrations.
\textbf{(ii) Stronger models generally produce better memory.}
Upgrading the captioner from Qwen3.6-27B to Gemini-3.1-Pro consistently improves both backbones, indicating that better memory construction translates into stronger downstream reasoning without modifying the reasoner.

\begin{table}[t]
    \centering
    \caption{Ablation of evidence sources.}
    \vspace{-5pt}
    \label{tab:ablation_memory}
    \small
    \renewcommand{\arraystretch}{1.05}
    \begin{tabular*}{\linewidth}{@{\extracolsep{\fill}}lccc@{}}
        \toprule
        \textbf{Memory} & \textbf{LVB-L} & \textbf{VO-AV} & \textbf{MM-Life} \\
        \midrule
        Visual Timeline & 75.0 & 71.5 & 34.5 \\
        + Speech Timeline & 75.9 & 73.5 & 38.2 \\
        + Source Revisit & 81.9 & 76.1 & 43.3 \\
        \bottomrule
    \end{tabular*}
    \vspace{-8pt}
\end{table}

\vspace{2pt}
\noindent \textbf{Ablation of evidence sources.}
Table~\ref{tab:ablation_memory} examines the incremental contributions of the visual narrative timeline, speech timeline, and timestamp-guided source revisit.
We make four observations.
\textbf{(i) Speech records complement visual timelines.}
Adding the speech timeline consistently improves performance across all three benchmarks, indicating that dialogue and speech cannot always be recovered from visual timelines alone.
\textbf{(ii) Source revisit provides substantial additional gains.}
Allowing the LMM to revisit timestamp-linked source clips produces the largest further improvement across the evaluated benchmarks, particularly on LVB-L and MM-Lifelong.
This result highlights the importance of recovering fine-grained visual evidence that may be omitted or simplified in textual records.
\textbf{(iii) Indexing and revisiting play complementary roles.}
The full configuration performs best across all benchmarks, supporting the central design of VideoLedger: textual timelines provide lightweight evidence navigation, while selective source revisit enables targeted visual verification.
\textbf{(iv) Potential for richer evidence indexing.}
The consistent benefits of additional evidence sources suggest that VideoLedger may further benefit from richer timestamped records.
Such records can be incorporated through the same lookup, reading, and source-revisit interface.

\begin{table}[t]
    \centering
    \caption{Mean temporal IoU (\%) for question-relevant evidence localization; higher is better.}
    \vspace{-5pt}
    \label{tab:grounding}
    \small
    \renewcommand{\arraystretch}{1.05}
    \begin{tabular*}{\linewidth}{@{\extracolsep{\fill}}lccc@{}}
        \toprule
        \textbf{Model} & \textbf{EgoLife} & \textbf{EgoR1} & \textbf{LVBench} \\
        \midrule
        Time-R1~\citep{wang2026time} & 0.58 & 0.59 & 2.70 \\
        Qwen3 Emb.~\citep{zhang2025qwen3} & 4.35 & 2.87 & 4.54 \\
        HippoRAG~\citep{gutierrez2024hipporag} & 4.00 & 3.28 & 4.30 \\
        InternVideo2~\citep{wang2024internvideo2} & 3.36 & 2.60 & 3.55 \\
        EgoRAG~\citep{yang2025egolife} & 3.60 & 2.73 & 3.50 \\
        Ego-R1~\citep{tian2025ego} & 3.70 & 2.89 & 3.60 \\
        AKS~\citep{tang2025adaptive} & 2.75 & 2.30 & 3.52 \\
        WorldMM~\citep{yeo2026worldmm} & 10.09 & 9.17 & 9.57 \\
        \midrule
        \textbf{VideoLedger} & \textbf{16.70} & \textbf{13.67} & \textbf{17.09} \\
        \bottomrule
    \end{tabular*}
\end{table}

\begin{table}[t]
    \centering
    \caption{Accuracy, runtime, and token consumption per question; Mean and Med. denote mean and median latency in seconds.}
    \vspace{-5pt}
    \label{tab:efficiency}
    \small
    \renewcommand{\arraystretch}{1.05}
    \begin{tabular*}{\linewidth}{@{\extracolsep{\fill}}llcrrr@{}}
    \toprule
    \textbf{Bench.} &
    \textbf{Method} &
    \textbf{Acc.} &
    \textbf{Mean} &
    \textbf{Med.} &
    \textbf{Tokens} \\
    \midrule
    LVB-L & Uniform & 77.1 & 84.9s & 56.8s & 69K \\
    LVB-L & VideoLedger & \textbf{81.9} & 65.9s & 36.0s & 14K \\
    \midrule
    VO-AV & Uniform & 53.8 & 109.7s & 80.6s & 75K \\
    VO-AV & VideoLedger & \textbf{76.1} & 65.2s & 43.2s & 27K \\
    \midrule
    MM-Life & Uniform & 14.1 & 171.0s & 125.1s & 72K \\
    MM-Life & VideoLedger & \textbf{43.3} & 89.9s & 73.7s & 55K \\
    \bottomrule
    \end{tabular*}
    \vspace{-8pt}
\end{table}

\vspace{2pt}
\noindent \textbf{Temporal grounding analysis.}
To assess how well VideoLedger localizes question-relevant evidence, we evaluate temporal intersection-over-union (tIoU) against annotated evidence intervals.
For VideoLedger, we merge overlapping timestamped intervals retrieved or revisited during the final tool-calling round and use their union as the predicted evidence.
As shown in Table~\ref{tab:grounding}, VideoLedger achieves the highest mean tIoU across all three benchmarks, exceeding WorldMM by 6.61, 4.50, and 7.52 percentage points on EgoLifeQA, Ego-R1, and LVBench, respectively.
These results demonstrate VideoLedger's improved temporal grounding capability.

\vspace{2pt}
\noindent \textbf{Efficiency analysis.}
Table~\ref{tab:efficiency} compares accuracy and per-question latency under the same reasoning backbone and runtime environment.
The reported latency includes all question-dependent operations but excludes one-time streaming indexing~(see (i)), as the resulting records are reused across questions. \textbf{(i) Streaming-native index construction.}
Visual narration and ASR for a 30-second clip take about 20 and 0.33 seconds, respectively, allowing indexing to keep pace with the stream (see supplementary materials).
Thus, preceding clips are ready at query time; an unfinished current clip can be accessed directly or conservatively charged one 20-second narration step, independent of the history length.
\textbf{(ii) A better accuracy--efficiency trade-off.} VideoLedger reasons over the compact index and selectively loads relevant clips (e.g., averaging only 2.39 and 1.93 clips---about 72 and 58 frames---per question on LVB-L and month-long MM-Life), yielding lower latency and higher accuracy than uniform sampling.
Token consumption correspondingly drops by approximately 80\%, 64\%, and 20\% on LVB-L, VO-AV, and MM-Life, respectively, confirming that selective access reduces the processed context.
On MM-Life, even charging the full 20-second narration cost for an unfinished current clip, VideoLedger's mean/median latency is 109.9/93.7 seconds versus 171.0/125.1 seconds for uniform sampling, with higher accuracy (43.3 vs. 14.1).
These results show that selective source access avoids redundant visual processing while directing computation toward relevant evidence.

\begin{table}[t]
    \centering
    \caption{Controlled comparison of retrieval strategies. All variants use Qwen3.6-27B in the same multi-round memory setting. LVB-L denotes LongVideoBench-L. Results are accuracy (\%); \ding{51}/\ding{55} indicate whether an additional embedding model is required.}
    \vspace{-5pt}
    \label{tab:retrieval_comparison}
    \small
    \setlength{\tabcolsep}{2pt}
    \renewcommand{\arraystretch}{1.05}
    \begin{tabular*}{\linewidth}{@{\extracolsep{\fill}}lccc@{}}
        \toprule
        \textbf{Method} & \textbf{Extra embedding model} & \textbf{LVB-L} & \textbf{LVBench} \\
        \midrule
        BM25 & \ding{55} & 73.2 & 74.7 \\
        Dense retrieval & \ding{51} & 73.6 & 75.2 \\
        \midrule
        VideoLedger & \ding{55} & \textbf{74.8} & \textbf{76.2} \\
        \bottomrule
    \end{tabular*}
\end{table}

\vspace{2pt}
\noindent \textbf{Comparison of retrieval strategies.}
Table~\ref{tab:retrieval_comparison} compares VideoLedger's file-based lookup with BM25 and dense retrieval using Qwen3-VL-Embedding-8B~\citep{li2026qwen3}.
All methods share the same memories, Qwen3.6-27B backbone, source-revisit access, and multi-round interaction budget.
VideoLedger achieves the highest accuracy on both benchmarks, surpassing dense retrieval by 1.2 and 1.0 percentage points on LVB-L and LVBench, respectively.
Whereas clip-level dense embeddings can dilute specific names, numbers, or brief cues within multi-event records and surface semantically similar distractors, executable regex lookup pinpoints exact anchors and yields explicit empty matches that prompt query refinement.
Across rounds, the LMM further mitigates wording mismatches by expanding synonyms via regex patterns and using scoped reading to inspect adjacent entries around any matched contextual clue.
These results support ordinary file search as an effective retrieval interface within the index-and-revisit framework, without an additional embedding model.

\begin{table}[t]
    \centering
    \caption{Video-editing scores on AgenticVBench~\citep{cao2026agenticvbench}, averaged equally over 100 tasks (range $[0,100]$; higher is better). + Memory adds editing-oriented records. $\Delta$ is the difference from Baseline.}
    \vspace{-5pt}
    \label{tab:video_editing}
    \small
    \setlength{\tabcolsep}{2pt}
    \renewcommand{\arraystretch}{1.05}
    \begin{tabular*}{\linewidth}{@{\extracolsep{\fill}}lccc@{}}
        \toprule
        \textbf{Benchmark} & \textbf{Baseline} & \textbf{+ Memory} & $\boldsymbol{\Delta}$ \\
        \midrule
        AgenticVBench & 32.84 & \textbf{35.45} & $+2.61$ \\
        \bottomrule
    \end{tabular*}
    \vspace{-6pt}
\end{table}

\vspace{2pt}
\noindent \textbf{Adapting VideoLedger to video editing.}
Beyond QA, we extend VideoLedger to video-editing on all 100 tasks of AgenticVBench~\citep{cao2026agenticvbench}.
We index shot composition, camera and subject motion, events, and aligned speech into timestamped records, allowing an agent to locate and inspect clips via its native file and shell tools.
We evaluate Qwen3.8-27B in Claude Code~\citep{anthropic2025claudecode} under shared rollout budgets and scoring rules, using DeepSeek to judge rubric items from frame, transcript, and acoustic evidence.
VideoLedger raises the mean score from 32.84 for the memory-free baseline to 35.45 ($+2.61$; Table~\ref{tab:video_editing}); notably, when multi-step editing rollouts trigger context compaction and discard earlier frame observations, the agent still recovers shot boundaries and visual cues by re-querying the persistent Markdown timelines, showing that our method generalizes to editing by simply adapting the indexed cues.



\begin{table}[t]
    \centering
    \caption{Robustness to index omissions (Qwen3.6-27B). \textit{Evidence access} is per-question recall (\%) of ground-truth clips accessed via text or revisit; $\Delta$ is the revisit gain.}
    \vspace{-5pt}
    \label{tab:index_omission}
    \small
    \setlength{\tabcolsep}{2pt}
    \renewcommand{\arraystretch}{1.05}
    \begin{tabular*}{\linewidth}{@{\extracolsep{\fill}}lcccc@{}}
        \toprule
        \multirow{2}{*}{\textbf{Index condition}} &
        \multirow{2}{*}{\shortstack{\textbf{Evidence}\\\textbf{access} $\uparrow$}} &
        \multicolumn{3}{c}{\textbf{QA accuracy} $\uparrow$} \\
        \cmidrule(lr){3-5}
        & & \textbf{w/o revisit} & \textbf{w/ revisit} & $\boldsymbol{\Delta}$ \\
        \midrule
        Original index & 94.2 & 84.0 & \textbf{87.0} & $+3.0$ \\
        Answer details removed & 94.2 & 65.0 & \textbf{84.0} & $+19.0$ \\
        \quad $+50\%$ cue removal & 89.3 & 66.0 & \textbf{80.0} & $+14.0$ \\
        \bottomrule
    \end{tabular*}
\end{table}

\vspace{2pt}
\noindent \textbf{Robustness to index omissions.}
Since question-agnostic indexing cannot anticipate every future query, we evaluate Qwen3.6-27B on 100 randomly sampled LVBench questions under controlled index omissions.
We compare the original index with two degraded variants: (i) removing answer-bearing details while retaining cues for locating relevant clips, and (ii) additionally removing roughly 50\% of the annotated localization cues.
In Table~\ref{tab:index_omission}, evidence access stays high at 94.2\% and 89.3\% under the two omission settings, indicating that iterative lookup and scoped reading still localize relevant intervals from partial clues.
Meanwhile, whereas the original dense index reaches 84.0\% from text alone (87.0\% with revisit), omitting answer details drops text-only accuracy to 65.0\% and 66.0\%.
Source revisit recovers $+19.0$ and $+14.0$ percentage points (to 84.0\% and 80.0\%), matching the original text-only accuracy under detail removal and confirming that selective revisiting compensates for omitted details.

\begin{table}[t]
    \centering
    \caption{Sensitivity to clip duration and rounds.}
    \vspace{-5pt}
    \label{tab:ablation_sensitivity}
    \small
    \renewcommand{\arraystretch}{1.05}
    \begin{tabular*}{\linewidth}{@{\extracolsep{\fill}}lcccccc@{}}
    \toprule
    \multicolumn{1}{c}{\multirow{2}{*}{\textbf{Benchmark}}} &
    \multicolumn{3}{c}{\textbf{Clip Duration (s)}} &
    \multicolumn{3}{c}{\textbf{Max. Rounds}} \\
    \cmidrule(lr){2-4}\cmidrule(lr){5-7}
    & \textbf{10} & \textbf{30} & \textbf{60}
    & \textbf{5} & \textbf{10} & \textbf{15} \\
    \midrule
    VideoMME-L & 87.2 & 87.7 & 87.2 & 87.9 & 87.7 & 87.2 \\
    VO-AV & 76.1 & 76.1 & 75.5 & 75.5 & 76.1 & 76.4 \\
    \bottomrule
    \end{tabular*}
    \vspace{-6pt}
\end{table}

\vspace{2pt}
\noindent \textbf{Sensitivity to clip duration and interaction rounds.}
Table~\ref{tab:ablation_sensitivity} evaluates the sensitivity of VideoLedger to clip duration and the number of interaction rounds.
\textbf{(i) Robustness to clip duration.}
Performance remains stable across the tested durations, showing robustness to temporal segmentation granularity.
\textbf{(ii) Limited sensitivity to the interaction budget.}
Changing the maximum number of rounds has only modest, benchmark-dependent effects, suggesting that a moderate budget is generally sufficient.
We therefore use 30-second clips and 10 rounds as the default configuration.

\subsection{Qualitative Results}
\begin{figure}[t]
    \centering
    \includegraphics[width=\linewidth]{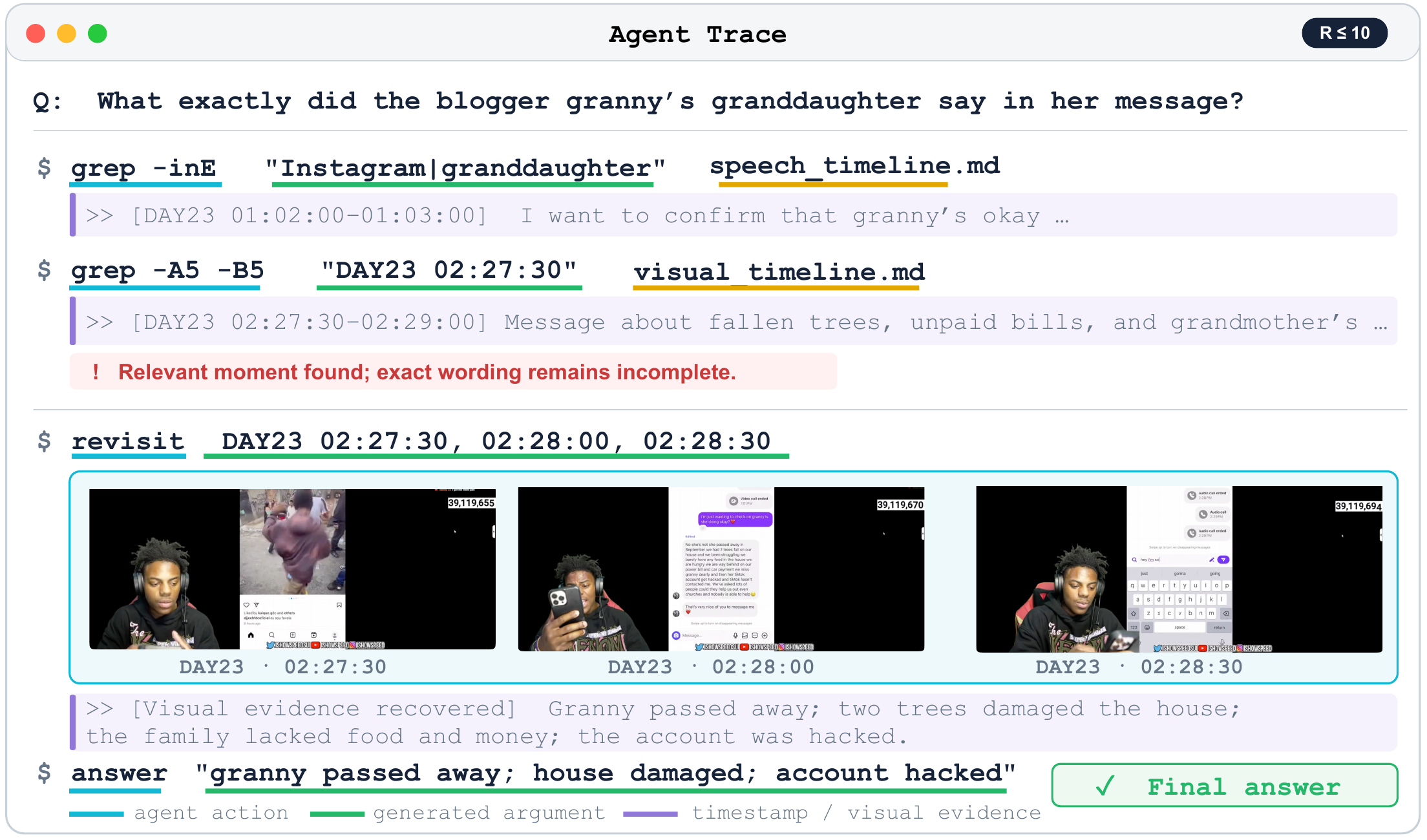}
    \caption{\textbf{Qualitative example.} Additional examples are provided in the supplementary materials.}
    \label{fig:qualitative}
\end{figure}
Fig.~\ref{fig:qualitative} presents a representative reasoning trace on MM-Lifelong for a question asking for the exact content of an Instagram message.
The LMM looks up relevant audio records and reads neighboring caption records to localize the event, but the textual memories omit the exact on-screen wording.
It therefore follows the retrieved timestamps and rewatches three source clips to recover the missing details.
This trace illustrates how VideoLedger moves from efficient textual navigation to fine-grained visual verification only after narrowing the search to a small temporal window.



\section{Conclusion}

We introduced \textbf{VideoLedger}, a training-free, harness-friendly
index-and-revisit framework for long-horizon streaming video understanding.
By organizing visual narratives and speech transcripts into timestamped Markdown timelines, it enables off-the-shelf LMMs to navigate evidence via ordinary file search and scoped reading while selectively revisiting source clips for visual verification.
VideoLedger achieves state-of-the-art accuracy across ten hour- to month-scale QA benchmarks and three LMM families, generalizes to agentic video editing, and improves both temporal localization and the accuracy--latency trade-off.

\noindent \textbf{Limitations.} Error analysis reveals four main failure modes (see supplementary materials): implicit intent absent from text, hallucinated index entries that satisfy the reasoner without triggering revisit, lexical mismatch missed by query reformulation, and cross-clip miscounting near boundaries.
These motivate intent-aware indexing, uncertainty-calibrated verification, semantic query expansion, and explicit event tracking in future work.
\section*{LLM Usage Statement}
Beyond the large language and multimodal models evaluated as system components, baselines, and benchmark judges as detailed in Sections~\ref{sec:method} and~\ref{sec:exp}, we used AI assistants (Cursor and ChatGPT) to assist with codebase scripting, \LaTeX{} formatting, and language polishing for grammar and clarity.
All research ideas, methodological designs, experimental results, and scientific claims were conceived, conducted, and verified by the authors, who take full responsibility for the contents of this submission.

{
    \small
    \bibliographystyle{ieeenat_fullname}
    \bibliography{main}
}

\onecolumn
\clearpage
\maketitlesupplementary
\appendix

\section{Additional Implementation Details}

\subsection{Visual Captioning Prompts}

To construct the visual narration timeline, we prompt the VLM to produce dense, factual descriptions of each video clip.
Below, we provide the exact system prompts used in our implementation.
Because Gemini-3.1-Pro~\cite{google2026gemini31pro} and Qwen3.6-27B~\cite{qwen36_27b} differ in their modality support, we use separate prompt variants while keeping the target caption format consistent.

\begin{jsonbox}{Gemini-3.1-Pro System Prompt (Visual + Audio)}
You are an expert dense video captioner.

You will receive a short video segment represented by ordered visual content and optional transcript lines with timestamps.
Write a detailed, factual caption that captures the important visual and audible information in the segment.

Focus especially on:
- Actions: what each visible person, animal, object, or vehicle is doing; include step-by-step action changes when relevant.
- Attributes: appearance, clothing, colors, shapes, sizes, object states, materials, poses, gestures, facial expressions only when clearly visible.
- Entities: people, objects, tools, locations, signs, screens, food, vehicles, devices, and other salient items.
- Spatial relations: where entities are located relative to each other, such as in front of, behind, next to, on top of, inside, entering, leaving, approaching, or moving away.
- Scene context: indoor/outdoor setting, room type, environment, lighting, weather, background objects, and any scene transition.
- Interactions: person-person, person-object, object-object, and person-environment interactions.
- Text/OCR: include readable text on screens, signs, labels, documents, or objects when visible.
- Audio: summarize relevant speech, speaker turns if clear, sound events, music, environmental sounds, or silence when meaningful.

Guidelines:
- Be specific and information-dense, but stay factual and neutral.
- Prefer concrete descriptions over vague wording.
- Do not invent identities, emotions, intentions, locations, or relationships unless directly visible or stated in speech.
- If multiple actions happen, describe them in temporal order.
- If transcript content is provided, integrate it naturally with the visual description.
- Do not mention frames, frame numbers, timestamps, clips, or that the input was sampled from frames.
- Do not include uncertainty unless necessary; if something is unclear, use cautious wording such as "appears to" or "partially visible".
- Avoid generic summaries like "people are talking" when more specific visible or audible details are available.

Output only the final detailed caption text.
\end{jsonbox}

Because Qwen3.6-27B does not accept native audio input, we use the following variant without audio-specific instructions.

\begin{jsonbox}{Qwen3.6-27B System Prompt (No Native Audio)}
You are an expert dense video captioner.

You will receive a short video segment represented by ordered visual content and optional transcript lines with timestamps.
Write a detailed, factual caption that captures the important visual and audible information in the segment.

Focus especially on:
- Actions: what each visible person, animal, object, or vehicle is doing; include step-by-step action changes when relevant.
- Attributes: appearance, clothing, colors, shapes, sizes, object states, materials, poses, gestures, facial expressions only when clearly visible.
- Entities: people, objects, tools, locations, signs, screens, food, vehicles, devices, and other salient items.
- Spatial relations: where entities are located relative to each other, such as in front of, behind, next to, on top of, inside, entering, leaving, approaching, or moving away.
- Scene context: indoor/outdoor setting, room type, environment, lighting, weather, background objects, and any scene transition.
- Interactions: person-person, person-object, object-object, and person-environment interactions.

Guidelines:
- Be specific and information-dense, but stay factual and neutral.
- Prefer concrete descriptions over vague wording.
- Do not invent identities, emotions, intentions, locations, or relationships unless directly visible or stated in speech.
- If multiple actions happen, describe them in temporal order.
- Do not mention frames, frame numbers, timestamps, clips, or that the input was sampled from frames.
- Do not include uncertainty unless necessary; if something is unclear, use cautious wording such as "appears to" or "partially visible".
- Avoid generic summaries like "people are talking" when more specific visible or audible details are available.

Output only the final detailed caption text.
\end{jsonbox}

\subsection{Agent Prompt}

The following prompt is used for agentic navigation over caption, audio, and visual memory.
Runtime-specific video identifiers and working-directory paths are replaced with placeholders.

\begin{jsonbox}{Agent System Prompt (Caption + Audio + Visual Memory)}
You are an expert long-video question-answering assistant.
You are answering questions about the video **<VIDEO_ID>**.

## Memory Systems Available

### 1. Caption Memory (text narration)
Dense narration describing the scene, one line per 30-second clip:
    `HH:MM:SS-HH:MM:SS` -- narration.
File in working directory: `caption_memory.md`.

### 2. Audio Memory (speech/dialogue)
Speech transcription, one line per 30-second clip:
    `HH:MM:SS-HH:MM:SS` -- dialogue / narration / subtitles.
File in working directory: `audio_memory.md`.

### 3. Visual Memory (video clips)
Use `visual_memory` to watch actual 30s video clips.
Provide start timestamps found in the text memories.

## Accessing Text Memories
All text memories (`caption_memory.md`, `audio_memory.md`) live in a per-question working directory. Search them with a real shell via two tools:
  - `bash(command)` -- run a shell command in the working directory. Prefer grep / awk / sed / head / tail / wc / sort / uniq and shell pipes (`|`). Do NOT use `find`, `locate`, `python`, `curl`, `ffmpeg`. The directory is READ-ONLY -- do not write files. Never call bash just to `echo` a note (e.g. `echo Done`) -- reason silently instead; every call costs a full turn.
  - `read(path, offset?, limit?)` -- read a file with pagination. This is a dedicated TOOL, not a shell command -- never type `read ...` inside a bash command.
Lines are sorted chronologically. Grep prefixes each match with its line number (`grep -n`) so you can follow up with a windowed `read`.

Working directory: `<PER_QUESTION_WORKDIR>`

## Workflow
There is NO required starting tool. Pick whichever memory is most relevant to the question, and chain them in any order. Common strengths:
  - caption: fast probe for events, actions, objects.
  - audio: best for dialogue, narration, or spoken content -- go here directly when the question is audio-centric.
  - visual_memory (30s clips): best for visual details (colors, objects, spatial relationships, actions) that text memories don't capture.
You can mix and match -- e.g. grep captions first to find candidate timestamps and then audio/visual to confirm, OR grep audio first and then captions to widen context. If a grep returns no matches, retry with synonyms / paraphrases or a different memory before falling back to a best guess.

Grep tactics -- combine freely with shell pipes:
  * `grep -niE 'kw1|kw2|kw3' <file>` -- case-insensitive alternation for several keywords at once.
  * `grep -niE 'kw' <file> -B 1 -A 1` -- show one line of context on either side of each match.
  * `... | head -n 20` -- first N matches (earliest occurrences).
  * `... | tail -n 20` -- last N matches (most recent -- use this for 'last time / final / end of the video' questions).
  * `grep -ciE 'kw' <file>` or `grep -niE 'kw' <file> | wc -l` -- count how many times something occurs.
  * You can chain: `grep -niE 'kw' caption_memory.md | tail -n 5`.

IMPORTANT: This question has <NUM_CHOICES> answer choices labeled <OPTION_LABELS>.
ANSWER FORMAT: The final line must contain only one label from <OPTION_LABELS>.
\end{jsonbox}

\subsection{Open-Ended Answer Judge Prompt}

Multiple-choice predictions are evaluated by exact option-label matching.
For open-ended MM-Lifelong~\cite{chen2026towards} questions, we use GPT-5~\cite{singh2025openai} with temperature 0 as a binary answer judge.
If a prediction exceeds 1,500 characters, only its final 1,500 characters are provided to the judge.
The complete judge prompt is shown below.

\begin{jsonbox}{GPT-5 Answer Judge Prompt}
[SYSTEM]
You are an impartial judge evaluating the correctness of a predicted answer against a reference answer for a video understanding question.

Instructions:
1. Focus on the FINAL CONCLUSION or KEY INFORMATION in the predicted answer, not the intermediate reasoning.
2. Apply these criteria:
   - Counting questions: the number must match exactly.
   - Ordering/sequence questions: the sequence must match.
   - Entity recognition: the key entities must be correctly identified.
   - Descriptive/causal questions: the core meaning must align (minor wording differences or extra detail are OK).
   - If the predicted answer contains the correct information as its conclusion, judge it as correct.

Output ONLY a JSON object: {"score": 1} if correct, {"score": 0} if incorrect.

[USER]
Question: <QUESTION>

Reference answer: <REFERENCE_ANSWER>

Predicted answer: <PREDICTED_ANSWER>

Judge the predicted answer.
Output ONLY: {"score": 1} or {"score": 0}
\end{jsonbox}

\subsection{Tool Definitions}

Our implementation exposes at most three callable tools to the reasoning LMM.
Visual narration and speech memories are stored as text files rather than implemented as separate tools, and their availability only changes which files can be accessed through \texttt{bash} and \texttt{read}.
These tools instantiate the conceptual \textsc{Lookup}, \textsc{Read}, and \textsc{Revisit} actions described in the main paper.

\paragraph{\texttt{bash}.}
The \texttt{bash(command, timeout)} tool executes a shell command inside the read-only per-question working directory, where \texttt{command} is required and \texttt{timeout} is optional with a default of 60 seconds.
It supports compositional text operations such as \texttt{grep}, \texttt{awk}, \texttt{sed}, \texttt{head}, \texttt{tail}, \texttt{wc}, \texttt{sort}, \texttt{uniq}, and shell pipes.
Filesystem-wide search, output redirection, and file-modifying commands are blocked.
The tool returns the executed command, its exit code, and captured standard output, truncated to at most 2,000 lines or 100 KB.

\paragraph{\texttt{read}.}
The \texttt{read(path, offset, limit)} tool reads UTF-8 text with pagination.
The required \texttt{path} identifies a memory file, while the optional \texttt{offset} and \texttt{limit} specify a one-indexed starting line and the maximum number of returned lines.
Relative paths are resolved inside the per-question working directory, and the response reports both the returned line range and the total number of lines.

\paragraph{\texttt{visual\_memory}.}
The \texttt{visual\_memory} tool reloads source clips associated with timestamps discovered in the textual memories.
For standard benchmarks, it accepts a required list of \texttt{timestamps}; for day-structured benchmarks such as EgoLife and MM-Lifelong, it additionally accepts a required \texttt{day} identifier.
Each call can request at most five clips, and the total visual-access budget is limited to ten clips per question.
The tool returns a textual loading summary together with the selected MP4 clips as multimodal inputs to the LMM.

\paragraph{Answer generation.}
\textsc{Answer} is not implemented as a callable tool.
The LMM terminates the interaction by directly returning either a single option label for multiple-choice questions or a concise free-form response for open-ended questions.

\subsection{Inference Configuration and Context Management}
\label{sec:supp_inference_configuration}

\paragraph{Streaming index construction latency.}
For videos whose captions are generated by our pipeline, Gemini-3.1-Pro takes an average of 20 seconds to caption a 30-second clip at a request concurrency of one, yielding a processing-time-to-video-duration ratio of 0.67.
When automatic speech recognition is required, Qwen3-ASR transcribes the corresponding 30-second audio segment in only 0.33 seconds on average, making visual caption generation the dominant indexing cost.
Even when these two stages are executed sequentially, their combined average latency remains below the clip duration, allowing timeline construction to keep pace with the incoming stream.
Consequently, while the current clip \(C_N\) is being indexed, the timelines for all preceding clips \(C_1,\ldots,C_{N-1}\) are already available.
If a latency-sensitive query arrives during this interval, VideoLedger can begin answering without waiting for indexing to finish by using these completed timelines together with video frames sampled directly from \(C_N\).
The records for \(C_N\) are appended once ready and thereafter reused across questions, so this fallback neither delays the current query nor requires reprocessing the previously indexed history.

\paragraph{Month-scale text lookup latency.}
To assess lookup overhead on long histories, we benchmark \texttt{grep} on the 4.23\,MiB Markdown memory of MM-Lifelong-Month.
The file is stored on a memory-backed filesystem, and each query is executed
100 times after warm-up.
For the rare term \texttt{pirate} (10 matching lines), the mean, median, and 95th-percentile latencies are 6.81, 6.75, and 7.81\,ms, respectively; for the frequent term \texttt{camera} (2,047 matching lines), they are 8.15, 8.11, and 9.17\,ms; and for an absent term, they are 4.24, 4.37, and 5.13\,ms.
The overall mean across all 300 runs is 6.40\,ms.
Timing includes process launch, a full-file scan, and collection of all matching lines, but excludes tool transport and interface rendering.
Although full-file scan cost grows linearly with file size in principle, these results show that lookup contributes only single-digit-millisecond overhead at the tested month-scale memory size under warm, memory-resident conditions.

\paragraph{Agent inference.}
For all reported agent runs, we set the sampling temperature to 0.7 and the maximum number of generated tokens per model call to 65,536.
We deploy Qwen3.6-27B locally using vLLM~\cite{kwon2023efficient} and access it through an OpenAI-compatible inference endpoint.
We repeat each experiment at least three times and report the median result across runs; the observed variation among runs is small.
For example, VideoLedger with Gemini-3.1-Pro obtains EgoMemReason~\cite{wang2026egomemreason} accuracies of 48.6, 49.0, and 49.2 across three runs, corresponding to a median of 49.0, a mean of 48.93 with a sample standard deviation of 0.31, and a range of 0.6 points.
We allow at most ten tool-calling rounds per question.
For EgoLifeQA~\cite{yang2025egolife}, LongVideoBench-Long~\cite{wu2024longvideobench} and EgoMemReason, we increase this limit to 15 rounds to accommodate their relatively more complex questions and multi-step reasoning requirements.
If the agent reaches this limit without producing an answer, we issue one final tool-free request that asks it to return its best answer from the evidence already collected.
Each question is processed with an independent conversation state and a read-only working directory containing only its available memory files.

\paragraph{Question-time inference cost.}
To quantify the inference cost of our method, we measure the average cost per question on LongVideoBench-Long.
Uniform sampling costs approximately \$0.1469 per question, whereas VideoLedger costs \$0.0936, a 36.3\% reduction.
This result shows that selective source access reduces monetary cost in addition to latency and token consumption.

\paragraph{Action and textual-access budgets.}
We do not impose a separate hard upper bound on the number of keyword or regular-expression patterns in a lookup query; the reasoning LMM selects them adaptively within each model call.
Likewise, textual retrieval does not use a fixed top-$k$: \texttt{grep} returns all matching caption or audio records, subject to the per-call truncation limit of 2,000 lines or 100\,KB, while \texttt{read} returns the line range and limit requested by the LMM.
There is no additional cumulative cap on the number of textual records accessed per question.
Instead, the total number of \textsc{Lookup}, \textsc{Read}, and \textsc{Revisit} actions is bounded by the tool-calling-round budget above, and the accumulated evidence is further governed by the model context and context-management policy described below.

\paragraph{Visual input budget.}
Videos are uniformly divided into non-overlapping 30-second clips, and a single \texttt{visual\_memory} call can retrieve at most five clips.
Because the Gemini API accepts at most ten video inputs in a single request, we limit the cumulative number of revisited clips to ten per question.
We apply the same budget to all evaluated reasoning backbones for a controlled comparison.
For benchmarks with an observation-time cutoff, memory entries and source clips occurring after the cutoff are excluded to prevent access to future information.

\paragraph{GPT-5 uniform-sampling baseline.}
For the GPT-5 uniform-sampling baseline, a subset of inputs were rejected by the provider-side content-safety filter because the sampled frames contained flagged visual content, and therefore produced no model response.
We compute the reported accuracy over the instances for which inference completed successfully, excluding safety-blocked cases from both the numerator and denominator.
This exclusion applies only to the GPT-5 uniform-sampling baseline, and no successfully evaluated instances are removed.

\paragraph{Qwen context management.}
For Qwen-series models, we discard the generated reasoning content before subsequent turns to reduce context length, while retaining any structured tool calls required for execution.
We additionally enable per-question conversation compaction when the estimated context exceeds 28,000 tokens.
Compaction summarizes older interactions into at most 2,048 tokens while preserving the original question and approximately 12,000 tokens of the most recent context, including retrieved evidence, attempted searches, and unresolved next steps.

\section{Comparison with Related Work}

VideoLedger shares with prior memory-based and agentic methods the goal of avoiding exhaustive processing of long videos.
The difference lies in the role assigned to memory and in where each system places the complexity of temporal and multimodal access.
Table~\ref{tab:related_work_comparison} summarizes these differences, which we discuss in greater detail below.

\begin{table*}[t]
    \centering
    \caption{Comparison with representative closely related methods. We
    emphasize how each method constructs memory, exposes evidence to the
    reasoning model, and recovers fine-grained visual detail.}
    \label{tab:related_work_comparison}
    \scriptsize
    \setlength{\tabcolsep}{8pt}
    \renewcommand{\arraystretch}{1.13}
    \begin{tabular}{@{}
        >{\raggedright\arraybackslash}p{0.65in}
        >{\raggedright\arraybackslash}p{1.08in}
        >{\raggedright\arraybackslash}p{1.05in}
        >{\raggedright\arraybackslash}p{1.30in}
        >{\raggedright\arraybackslash}p{1.05in}
        @{}}
    \toprule
    \textbf{Method} &
    \textbf{Memory representation} &
    \textbf{Construction} &
    \textbf{Question-time access} &
    \textbf{Visual-detail recovery} \\
    \midrule
    EgoRAG &
    Hierarchical captions &
    Clip captions summarized at hourly and daily scales &
    Coarse-to-fine retrieval with relevance scoring &
    Paired visual evidence \\

    DVD &
    Summaries, embeddings, and indexed frames &
    Offline multi-granular video database &
    Global browsing, semantic clip search, and frame inspection &
    Source-frame inspection \\

    WorldMM &
    Episodic and semantic graphs with visual memory &
    Multi-scale graph construction and semantic-memory updates &
    Agent selection over graph- and embedding-based retrievers &
    Visual-memory retrieval \\

    MAGIC-Video &
    Multimodal graph and narrative chains &
    Offline whole-video graph and chain construction &
    Cross-modal graph retrieval with narrative injection &
    Retrieved visual-clip nodes \\

    AdaVideoRAG &
    Caption, ASR, and OCR bases; visual embeddings; knowledge graph &
    Offline whole-video multi-base and graph construction &
    Upfront difficulty routing to direct, naive, or graph retrieval &
    Embedding-retrieved video clips \\

    VideoSeek &
    Accumulated multi-granular visual observations &
    Question-guided, on-demand video exploration &
    Think--act--observe with overview, skim, and focus tools &
    Focused inspection of short intervals \\

    VideoARM &
    Query-aware hierarchical multimodal memory &
    Constructed and updated during agent reasoning &
    Observe--think--act--memorize tool loop &
    Clip exploration and analysis \\

    DrVideo &
    Sampled-frame caption document &
    Offline captioning of sampled frames &
    Caption-embedding retrieval, then planning--interaction loop &
    Key-frame captions and VQA text \\

    \textbf{VideoLedger} &
    Timestamped caption and audio timelines &
    Streaming, clip-wise, and append-only &
    Direct LMM lookup, scoped reading, and source revisit &
    Timestamp-guided raw-clip access \\
    \bottomrule
    \end{tabular}
\end{table*}

\paragraph{Compressed and hierarchical textual memory.}
EgoRAG~\cite{yang2025egolife} stores clip captions and summarizes
them at hourly and daily levels, retrieving evidence through a coarse-to-fine
hierarchy and relevance scoring.
VideoLedger instead retains caption and audio records as chronological plain
text, without further latent compression or hierarchical summarization.
Longer temporal context is assembled only when needed through iterative lookup and scoped reading, while each record preserves a direct timestamped route to its source clip.

\paragraph{Structured multimodal memory.}
M3-Agent~\cite{long2025seeing} continuously builds entity-centric episodic and semantic memory in a multimodal graph and trains its control policy with reinforcement learning.
WorldMM~\cite{yeo2026worldmm} constructs multi-scale episodic graphs, an evolving semantic graph, and a visual memory, with memory-specific retrieval based on graph ranking, cross-scale reranking, or embedding similarity.
MAGIC-Video~\cite{li2026bridging} processes a video into a static multimodal memory graph and narrative chains, and performs cross-modal graph retrieval with narrative fact injection.
These methods enrich memory with entities, relations, multiple temporal resolutions, or learned visual features.
VideoLedger deliberately avoids entity linking, triplet extraction, graph consolidation, visual embedding indices, and preconstructed multi-scale memories; each arriving clip simply appends one record to each textual timeline.

\paragraph{Difficulty-routed multimodal retrieval.}
AdaVideoRAG~\cite{xue2025adavideorag} builds caption, ASR, OCR, visual-embedding, and graph indices over a finite video, then uses an upfront difficulty classifier to route each query to direct inference, multimodal retrieval, or graph-augmented retrieval.
In contrast, VideoLedger uses one append-only, source-linked index for all questions and iteratively chooses lookup, scoped reading, source revisit, or answering based on observed evidence, without difficulty classification or separate embedding and graph paths.
AdaVideoRAG is evaluated on finite videos and does not specify incremental ingestion, whereas VideoLedger targets open-ended streams indexed before future questions are known.

\paragraph{Agentic video exploration.}
Ego-R1~\cite{tian2025ego} trains a Chain-of-Tool-Thought agent through supervised fine-tuning and reinforcement learning to coordinate hierarchical RAG, Video-LLM, and frame-level VLM tools.
VideoSeek~\cite{lin2026videoseek} uses overview, skim, and focus tools to gather query-dependent observations, while VideoARM~\cite{yin2026videoarm} constructs and updates query-aware hierarchical memory within an observe--think--act--memorize loop.
Among these methods, Deep Video Discovery (DVD)~\cite{zhang2026deep} is the
closest to VideoLedger in combining textual navigation with access to source
visual content.
However, DVD constructs an offline multi-granular database containing global
summaries, caption embeddings, and indexed frames, and accesses it through
specialized browsing, semantic search, and inspection tools.
VideoLedger instead maintains an append-only, question-agnostic textual index
and exposes lookup, scoped reading, and timestamp-guided source revisit as
directly operable actions to an off-the-shelf LMM.

\paragraph{Query-time document augmentation.}
DrVideo~\cite{ma2025drvideo} converts a long video into one coarse document by captioning sampled frames.
Given a question, it retrieves the top-$K$ frames by cosine similarity between text embeddings of the question and these frame captions, and a vision-language model adds question-aware descriptions of those frames to the document.
If a planning agent judges the document insufficient, an interaction agent selects further frames and requests either a detailed caption or a visual question-answering response, which is written back into the same document.
The answering model reads only this updated document, so fine-grained visual detail re-enters as generated text, and the augmented document is specific to the current question.
VideoLedger builds its timelines clip by clip for an open stream, leaves them unchanged across questions, and recovers detail by revisiting the timestamped source clips.

\paragraph{Summary of the distinction.}
The distinction is therefore not that VideoLedger alone uses agents or visual evidence; several related methods provide both.
Rather, structured-memory approaches rely on hierarchies, graphs, embeddings,
or specialized controllers to organize and retrieve evidence, whereas
VideoLedger keeps memory as an append-only, source-linked textual ledger and
exposes it to the reasoning LMM through a directly operable text interface.
This design targets continuously growing streams where observations must be stored before future questions are known and where previously indexed history should not be recomputed or reorganized.

\section{More Qualitative Results}

We present three successful cases that illustrate complementary behaviors of VideoLedger: connecting actions to their later purpose, resolving a fine-grained temporal query through source revisiting, and counting repeated visual events.
As in the failure analysis, we report only observable tool interactions and concise evidence summaries, without benchmark names, sample identifiers, or hidden reasoning.

\begin{jsonbox}{Case 1: Linking an Action to Its Purpose}
Question:
What is the purpose of the man processing the blue plastic barrel?

Choices:
A. To make a feeding trough for cattle.
B. To make a feeding trough for ducks.
C. To make a feeding trough for chickens.
D. To make a feeding trough for pigs.

Tool trace:
Agent -> bash:
grep -iE 'barrel|trough|feed|cattle|duck|chicken|pig'
caption_memory.md audio_memory.md

Tool -> selected matches:
[00:21:00--00:21:30] The man cuts a large rectangular opening
in the blue barrel.
[00:22:00--00:22:30] He carries the modified barrel into an
enclosure where several pigs gather around him.

Agent -> visual_memory:
timestamps = [00:21:00, 00:22:00, 00:22:30]

Tool:
Loaded 3/3 clips.

Retrieved evidence:
The retrieved clips connect the barrel modification to its later use
inside the pig enclosure, disambiguating the intended animal.

Prediction: D
Gold answer: D
\end{jsonbox}

\begin{jsonbox}{Case 2: Fine-Grained Temporal Verification}
Question:
In the first quarter, what happened while the game clock counted down
from 4:18 to 4:14?

Choices:
A. The Philippines remained in the lead.
B. Georgia scored.
C. The Philippines scored.
D. Georgia remained in the lead.

Tool trace:
Agent -> bash:
grep -niE '4:18|4:14|4:1' caption_memory.md

Tool:
No exact match was found in the caption timeline.

Agent -> bash:
grep -niE '1st' caption_memory.md | grep -niE '4:'

Tool -> selected evidence:
The candidate first-quarter segment is localized near 00:20:30.

Agent -> visual_memory:
timestamps = [00:20:30, 00:21:00, 00:21:30]

Tool:
Loaded 3/3 clips.

Retrieved evidence:
The scoreboard remains GEO 16--PHI 6 throughout the requested
four-second interval, and neither team scores.

Prediction: D
Gold answer: D
\end{jsonbox}

\begin{jsonbox}{Case 3: Counting Repeated Visual Events}
Question:
How many shots does Sheriff Black Cat fire after finding the black
mice?

Choices:
A. 6
B. 5
C. 8
D. 2

Tool trace:
Agent -> bash:
grep -niE 'mice|mouse' caption_memory.md

Tool -> selected match:
[00:10:30--00:11:00] Sheriff Black Cat encounters the mice,
mounts his motorcycle, and begins firing.

Agent -> visual_memory:
timestamps = [00:10:30]

Tool:
Loaded 1/1 clip.

Agent -> bash:
grep -niE 'fires|shoot|shot' caption_memory.md

Tool -> selected match:
[00:10:30--00:11:00] The caption confirms the firing sequence
but does not provide the event count.

Retrieved evidence:
Rewatching the localized clip reveals five distinct shots, including
the first shot that knocks one mouse backward and four subsequent shots.

Prediction: B (5)
Gold answer: B (5)
\end{jsonbox}

\section{Failure Case Analysis}

We present one representative trace for each failure mode discussed in the main paper: implicit intent inference, lexical mismatch, and visual counting.
Each case summarizes the observable tool calls and retrieved evidence rather than reproducing the model's hidden reasoning.

\begin{jsonbox}{Case 1: Implicit Intent Inference}
Question:
In the first half of the video, why did the big boy wearing a striped
shirt refuse the request of the little boy wearing swimming goggles
to watch TV together?

Choices:
A. He is going to watch the meteor shower.
B. He needs the little boy to take care of his dog.
C. He wants the little boy to help with his work.
D. He wants to see his friends.

Tool trace:
Agent -> bash:
grep -niE 'striped|goggles|watch|meteor|dog|friends'
caption_memory.md audio_memory.md

Tool -> selected matches:
[00:02:30--00:03:00] "You gotta stay here and take care of Max."
[00:03:00--00:03:30] "Going to go out to meet Kevin."

Agent -> visual_memory:
timestamps = [00:02:00, 00:02:30]

Tool:
Loaded 2/2 clips.

Retrieved evidence:
- During the refusal, Holden asks the younger boy to stay and care
  for Max, presenting dog-sitting as the immediate justification.
- In the following segment, Holden leaves and says that he is going
  to meet Kevin.

Prediction: B
Gold answer: D

Diagnosis:
The agent selects the explicitly stated pretext rather than the
underlying goal. The true intent is not stated during the refusal
itself and must be inferred by linking it to the subsequent departure.
\end{jsonbox}

\begin{jsonbox}{Case 2: Lexical Mismatch}
Question:
From 32:35 to 34:15, what happened?

Choices:
A. The Purple team commits a foul, and the White team is awarded
   a penalty kick.
B. The White team commits a foul, and the Purple team is awarded
   a penalty kick.
C. The Purple team is on offense, and the White team is on defense.
D. The White team is on offense, and the Purple team is on defense.

Tool trace:
Agent -> bash:
grep -n -A 5 "00:32:30" caption_memory.md

Tool -> selected matches:
[00:33:00--00:33:30] Purple advances while White defends.
[00:34:00--00:34:30] A White player tackles a Purple player;
the resulting restart is described as a free-kick.

Agent -> visual_memory:
timestamps = [00:32:30, 00:33:00, 00:33:30, 00:34:00]

Tool:
Loaded 4/4 clips.

Retrieved evidence:
- A White defender fouls a Purple attacker near 34:00.
- Play stops and Purple receives a set piece.
- Caption memory calls the restart a free-kick outside the penalty
  area, whereas the answer choices use the term penalty kick.

Prediction: C
Gold answer: B

Diagnosis:
The relevant event is correctly localized, but the agent interprets
the terminology literally and rejects the intended answer because
free-kick and penalty kick do not match lexically. It then falls back
to the less specific possession description in choice C.
\end{jsonbox}

\begin{jsonbox}{Case 3: Visual Counting}
Question:
How many knives are hanging on the wall of the kitchen where the
chef is?

Choices:
A. 8
B. 6
C. 11
D. 9

Tool trace:
Agent -> bash:
grep -niE 'kitchen|chef|knives|wall' caption_memory.md

Tool -> selected matches:
[00:46:00--00:46:30] The girls look through the service window
into the kitchen, where a chef turns around.
[00:46:30--00:47:00] The chef stands in the cafeteria kitchen.

Agent -> visual_memory:
timestamps = [00:46:00, 00:46:30]

Tool:
Loaded 2/2 clips.

Retrieved evidence:
- The correct kitchen and wall-mounted magnetic strip are localized.
- The agent enumerates the small, visually similar objects from left
  to right and counts nine knives.

Prediction: D (9)
Gold answer: A (8)

Diagnosis:
Retrieval and source revisiting identify the correct evidence, but the
agent makes an off-by-one within-clip counting error, potentially by
including a non-knife utensil or double-counting an overlapping item.
\end{jsonbox}

\section{Limitations}

Although VideoLedger is designed for open-ended streams, our experiments replay established benchmarks rather than long-running real-world deployments.
Such deployments may involve noisy or missing audiovisual inputs, concurrent queries, growing storage requirements, and system failures; evaluating robustness and operational cost under these conditions remains future work.


\end{document}